\documentclass[runningheads]{llncs}
\usepackage[T1]{fontenc}
\usepackage{newtxtext}
\usepackage[varvw]{newtxmath}
\usepackage{graphicx}
\graphicspath{{sources/}}
\usepackage{threeparttable}
\usepackage{orcidlink}
\usepackage{booktabs}
\usepackage{array}
\usepackage{multirow}
\usepackage{xcolor}
\usepackage{hyperref}
\hypersetup{hidelinks,
  pdftitle={Findings of the SIMBig 2026 Shared Task on Automatic Speech Recognition and Language Resources for Indigenous Languages of South America},
  pdfauthor={Elwin Huaman and Johanna Cordova}}
\begin{document}
\title{Findings of the SIMBig 2026 Shared Task on Automatic Speech Recognition and Language Resources for Indigenous Languages of South America}
\titlerunning{Findings of the Shared Task on ASR for Indigenous Languages of South America}
%
\author{Elwin Huaman\inst{1,2}\orcidlink{0000-0002-2410-4977}   \and
  Johanna Cordova\inst{2}\orcidlink{0000-0001-5950-5271} 
  \and 
  Juan Antonio Lossio-Ventura\inst{3}\orcidlink{0000-0003-0996-2356} 
  \and 
  Hugo Alatrista-Salas\inst{4}\orcidlink{0000-0001-5252-4728} 
  \and
  Damien Nouvel\inst{2}\orcidlink{0000-0001-8866-4028} 
  \and
  Anna Korhonen\inst{1,2}\orcidlink{0000-0002-3692-3144}}
\authorrunning{E. Huaman et al.}
\institute{Centre for Human-Inspired Artificial Intelligence, University of Cambridge, UK
\and 
Language Technology Lab, University of Cambridge, UK\\
\email{elh97@cam.ac.uk} \and
ERTIM, Inalco, Paris, France \and
National Institute of Mental Health, National Institutes of Health,
Bethesda, MD, USA \and
De Vinci Research Center, De Vinci Higher Education, Paris, France}
\maketitle              
\begin{abstract}
This paper presents the findings of the SIMBig 2026 Shared Task. Task~1 asked for ASR of Puno Quechua, trained on Mozilla Common Voice data and evaluated on a new, separately recorded test set of scripted and spontaneous speech. Task~2 invited ASR for any Indigenous language of South America without one, and Task~3 asked for educational and literacy resources. Thirty-five teams from 14 countries registered. Ten teams submitted 12 Task~1 systems, one team a Task~2 system for Mapuzugun, and eight teams a Task~3 resource. The best Task~1 systems adapt a large multilingual model already trained on Puno Quechua and select among many candidate transcriptions (word error rate 11.9\%). The best Task~3 resource, Wasi-y-kuna-pi, is a morphology reader that aligns each Puno Quechua word to Common Voice recordings, so that learners can hear every word and suffix.
\end{abstract}
\section{Introduction}
\label{sec:intro}
South America holds about a quarter of the world's language families and isolates~\cite{michael2021classification}, and Quechua alone has 8--10 million speakers~\cite{kann2022americasnli}. Several of these languages have official status, yet schooling is mostly in dominant languages (e.g., Spanish) and literacy in Indigenous languages is limited, so speech is the modality in which digital tools could reach most speakers. In speech technology, the pre-training data of the XLS-R model contain two hours of Guaran\'i and no other Indigenous language of the continent~\cite{babu2022xlsr}, and published automatic speech recognition (ASR) for these languages rests on small corpora with incomparable test sets and metrics~\cite{romero2024automatic}.

Shared tasks fix data, metric, and test set and compare many systems on them. For Indigenous languages of South America, ASR has had, to our knowledge, two small tracks~\cite{peterson2021openasr20,ebrahimi2022findings}, and hidden-test evaluation of multilingual ASR has found public-set scores optimistic~\cite{shi2023findings}. The SIMBig 2026 Shared Task was designed to give comparable numbers on a hidden test set recorded for the task with native speakers and to draw regional teams to the problem.

Puno Quechua, a Southern Quechua variety spoken by approximately 465{,}000 people in southern Peru~\cite{huaman2026puno}, shows both the opportunity and the difficulty. Community campaigns have recently produced open scripted and spontaneous speech data in Mozilla Common Voice~\cite{huaman2026quechua,huaman2026puno}, and a massively multilingual model now lists the language~\cite{omnilingual2025}. However, the language is agglutinative, most of its word forms are rare, spontaneous speech mixes in Spanish words, and few speakers read or write it, so transcription is slow. The first edition of the shared task comprised three tasks, which asked for:
\begin{itemize}
    \item \textbf{Task~1}, ASR of Puno Quechua and evaluated on a hidden-test set.
    \item \textbf{Task~2} ASR system for any Indigenous language of South America that lacked one.
    \item \textbf{Task~3} Educational and literacy resources built on Indigenous-language datasets.
\end{itemize}

Beyond reporting the results, we discuss some findings: (1) Adapting a model already trained on the language works, mainly for scripted speech. (2) Broadly pre-trained models score about as well on spontaneous as on scripted speech. (3) Unseen word forms matter more than the spelling differences. (4) Scores vary across speakers within a speech type as much as between speech types.

\section{Speech Technology for Indigenous Languages of South America}
\label{sec:related}
Recent classification counts 108 independent genealogical units in South America, 53 of them isolates and only seven large families~\cite{michael2021classification}. Speakers concentrate in a few languages: Quechua (8--10 million), Guaran\'i (6--10 million, mainly in Paraguay, where it is official) and Aymara (more than two million, in Bolivia, Peru and Chile)~\cite{kann2022americasnli,ebrahimi2022findings}. Transmission is nevertheless falling: in 2017, only 22\% of households where a parent had grown up speaking Quechua had a child with Quechua as mother tongue, 5.9 points fewer than in 2007~\cite{inei2019hogares}. Schooling is mostly in Spanish, and many speakers do not read or write their language~\cite{huaman2026puno,zevallos2022huqariq}, which shapes how speech data can be collected and validated~\cite{cordova2026creating}.

A systematic review of AI and NLP for Indigenous languages of the Americas finds records mentioning 34 ASR studies~\cite{cruz2026artificial}. Southern Quechua has received the most attention, from hidden Markov model recognisers on radio speech~\cite{zevallos2020automatic} to crowdsourced corpora for Quechua, Aymara and Shipibo-Konibo~\cite{zevallos2022huqariq}. Other languages nevertheless have few speech corpora, often a single recent dataset~\cite{taguchi2024killkan,ebrahimi2022findings,duan2020resource}. Recent work fine-tunes self-supervised encoders such as XLS-R, but error rates remain high and hard to compare because test sets and metrics
differ~\cite{romero2024automatic}. Agglutinative morphology inflates word-level errors, and code-switching with Spanish is common but rarely evaluated~\cite{zevallos2020automatic,taguchi2024killkan}.

Puno Quechua (ISO 639-3 \texttt{qxp}) is a Southern Quechua (Quechua II-C) variety of the Quechua--Collao group, with ejective and aspirated stops and affricates~\cite{huaman2026puno}. The official 1985 alphabet writes three vowels and marks ejectives with an apostrophe and aspirates with \emph{h}~\cite{zuniga1987sobre}, however, Five-vowel spellings with \emph{e} and \emph{o} remain common in Quechua varieties, e.g., Cusco Quechua (ISO 639-3 \texttt{quz})~\cite{cordova2026creating}. Dedicated speech resources are recent: onboarding to Mozilla Common
Voice~\cite{huaman2026quechua} and a participatory campaign that produced a 66-hour corpus and the first ASR benchmark for the Puno Quechua variety~\cite{cordova2026creating,huaman2026puno}.

Among multilingual speech models, XLS-R was pre-trained on 436K hours in 128 languages~\cite{babu2022xlsr} and Omnilingual ASR on 4.3M hours in more than 1{,}600 languages, among them Quechua varieties (like Puno Quechua: \texttt{qxp}), Aymara and Guaran\'i~\cite{omnilingual2025}. MMS recognises several of these languages, among them Cusco, Ayacucho and South Bolivian Quechua, Aymara and Guaran\'i, but covers Puno Quechua only for language identification\footnote{\url{https://dl.fbaipublicfiles.com/mms/misc/language_coverage_mms.html}}~\cite{pratap2024mms}, so adaptation remains central: continued pre-training, low-rank adaptation (LoRA), distillation and $n$-gram language models.

\section{Shared Tasks}
\label{sec:overview}
The registration form received 37 entries from 35 teams (two duplicates merged) in 14 countries, 16 of the teams in Peru. Teams could register for several tasks: 28 registered for Task~1, 15 for Task~2, 17 for Task~3, and 7 for all three. Ten of the 28 Task~1 teams (36\%) submitted transcriptions of the test set. One of them submitted three systems, for 12 systems in total. Task~2 received one paper, so its competition was postponed. Task~3 received nine resources with papers, one of which was desk-rejected. Results were announced at SIMBig 2026 and are on the public leaderboard\footnote{\url{https://quechuabase.github.io/SimBigASR2026/}}.

\subsection{Task 1: Puno Quechua ASR}
\label{sec:task1}
\label{sec:t1-data}

\subsubsection{Training data.}
Participants trained on Common Voice \emph{Scripted Speech} v27~\cite{mdc_scs27}, 25{,}423 clips (34.9~h) read by 81 speakers from 2{,}071 prompt sentences, and \emph{Spontaneous Speech} v5~\cite{mdc_sps5}, 7{,}305 answers to open questions (35.4~h) from 110 speakers, of which only 1{,}074 clips (5.2~h) have a validated transcription. We released a curated version of the \emph{Scripted Speech} prompts in a consistent Puno Quechua spelling, which serves as the reference spelling. Finally, teams were free to create their own train/dev/test splits. 

\subsubsection{Test benchmark.}
The test set for the shared task was recorded separately from Common Voice. It has 659 clips (59.3 minutes, 3{,}881 words) from 7 speakers. The \emph{scripted} subset has 438 clips (1{,}537 words) of short read prompts of 2--10 words, from two female and two male speakers in their twenties and thirties. The \emph{spontaneous} subset has 221 clips (2{,}344 words) of answers to open questions of 1--36 words, from two women and one man aged 60 or older, whose answers were recorded with a younger facilitator and transcribed by a native speaker. 
The test set is not released with this paper; it is being prepared for a larger release.

\subsubsection{Evaluation.}
Hypotheses and references are normalised (Unicode NFC, lowercase, typographic apostrophes mapped to \texttt{'}, other punctuation removed). Word error rate (WER) and character error rate (CER, spaces included) are pooled over all 659 clips, and the official score is their mean, $(\mathrm{WER}+\mathrm{CER})/2$. We rank the 12 systems, not teams.

\subsubsection{Baselines.}
\label{sec:t1-baselines}
\label{sec:t1-systems}
Baselines are shown but not ranked: \textbf{XLS-R-CPT-validated} and \textbf{XLS-R-CPT-silver}~\cite{huaman2026puno}. Additionally, we ran \textbf{omniASR-LLM-7B} off the shelf as a baseline. Finally, to measure what adaptation added, we also ran, after the evaluation period, the whole Omnilingual ASR family off the shelf. They are not zero-shot for the language: Omnilingual ASR was trained on about 9.9~h of labelled Puno Quechua~\cite{omnilingual2025}, and has seen the text of every Common Voice \textit{Scripted Speech} training sentence.

\begin{table}[t]
\centering
\caption{Participating systems (self-reportted). LM: external language model or reranker (scr./spo.: for scripted/spontaneous clips only); Sel.: system combination or candidate selection; Type: uses the scripted/spontaneous label of test clips; Dev: development sentences held out from training (held-out) or shared with it (seen); Code: released code or models. Arch.: LLM = LLM-ASR, S2S = sequence-to-sequence; n.s.: not stated; Team-$N$: team number, where $N$ = paper number.}
\label{tab:systems}
\setlength{\tabcolsep}{2.5pt}
\scriptsize
\begin{tabular}{lllccclc}
\toprule
System & Base model(s) & Arch. & LM & Sel. & Type & Dev & Code\\
\midrule
Chana-L & omniASR-LLM-7B (LoRA) + student pool & LLM, CTC, S2S & \checkmark & \checkmark & & held-out$^{c,d}$ & --\\
Chana-M & distilled omniASR students + pool & LLM, CTC, S2S & \checkmark & \checkmark & & held-out$^{c}$ & --\\
Chana-S & distilled omniASR-LLM-300M & LLM & \checkmark & \checkmark & & held-out$^{c}$ & --\\
Espiral & omniASR-LLM-7B (LoRA) + omniASR-CTC-1B & LLM, CTC & \checkmark & \checkmark & & held-out$^{c}$ & \href{https://github.com/Sekinal/simbig2026-puno-quechua-asr}{code}\\
Uyariq & XLS-R 300M CPT ($\times$2) + omniASR-CTC-300M & CTC & \checkmark & \checkmark & & held-out$^{c}$ & --\\
Team-14 & XLS-R-CPT; $\times$5 + omniASR-LLM/CTC-3B (spo.) & CTC, LLM & \checkmark & \checkmark & \checkmark & held-out$^{a,c}$ & \href{https://huggingface.co/ayayon/simbig2026-qxp-asr}{models}\\
Innova & XLS-R-CPT-silver & CTC & spo. & & & held-out$^{b}$ & \href{https://github.com/raymond1242/asr-puno-quechua}{code}\\
CSILAB & XLS-R-CPT-validated & CTC & scr. & & \checkmark & seen & --\\
QASR & XLS-R 300M; XLS-R-CPT-validated (spo.) & CTC & \checkmark & & \checkmark & seen & \href{https://github.com/iranalvarez27/quechua-puno-asr-hybrid}{code}\\
USP & w2v-BERT 2.0 & CTC & & & & held-out & \href{https://github.com/rmaacario/qxp-simbig2026}{code}\\
Team-4 & XLS-R 300M (CPT Mapuzugun$\to$Quechua) & CTC & & & & n.s. & --\\
UCSP & Whisper large-v3-turbo (LoRA) & S2S & & & & seen & --\\
\bottomrule
\end{tabular}

\smallskip
\raggedright
$^{a}$~Held out from acoustic training, but present in the language-model text.
$^{b}$~Configuration selected with a sibling model on a speaker- and text-disjoint split; the submitted model trains on all sentences.
$^{c}$~Held out from the team's own training only.
$^{d}$~The final model was also trained on recordings of the held-out prompts.
\end{table}

Table~\ref{tab:systems} summarises the 12 systems in three families. 
\textbf{Omnilingual LLM-ASR with candidate selection:} Chana-NLP adapt omniASR-LLM-7B with LoRA as a teacher, distil it into smaller students and pick the output with a learned pairwise reranker. Their three systems differ in the candidate pool: one 300M student, about ten models, or these plus the teacher. Espiral rescore $N$-best lists. 
\textbf{Fine-tuned XLS-R CTC with $n$-gram language models:} Team-14, Innova, CSILAB and QASR continue fine-tuning, mostly from the organisers' XLS-R-CPT checkpoints, and decode with an $n$-gram language model. Team-14 add minimum-Bayes-risk selection over seven systems for spontaneous speech. Uyariq fine-tune two XLS-R models from the organisers' continued-pre-training checkpoint and jointly decode them with an off-the-shelf omniASR-CTC model.
\textbf{Other encoders:} USP fine-tune w2v-BERT~2.0, Team-4 test cross-lingual continued pre-training of XLS-R via Mapuzugun, and UCSP adapt Whisper large-v3-turbo with LoRA. The $n$-gram models of Team-14, CSILAB and QASR include the curated Common Voice \emph{Scripted Speech} prompts.

\subsubsection{Results.}
\label{sec:t1-results}

\begin{table}[t]
\centering
\caption{Official Task~1 results. Score $=(\mathrm{WER}+\mathrm{CER})/2$ (\%), pooled over the test benchmark, with 95\% confidence intervals (CI) from the clip-level bootstrap. Score$_\mathrm{scr}$, Score$_\mathrm{spo}$: score on the scripted and spontaneous subsets. Horizontal rules separate groups of statistically tied systems. Bold: best, underlined: second best among participant systems. Baselines (bottom) are not ranked.}
\label{tab:results}
\footnotesize
\setlength{\tabcolsep}{4pt}
\begin{tabular}{rlrrrrrr}
\toprule
\# & System & Score & 95\% CI & WER & CER & Score$_\mathrm{scr}$ & Score$_\mathrm{spo}$\\
\midrule
1 & Chana-L & \textbf{7.25} & [6.46, 8.03] & \textbf{11.93} & \textbf{2.57} & \underline{6.01} & \textbf{8.06}\\
2 & Chana-M & \underline{7.37} & [6.56, 8.14] & \underline{12.11} & \underline{2.64} & \textbf{5.94} & \underline{8.31}\\
\midrule
3 & Espiral & 8.08 & [7.23, 8.92] & 13.37 & 2.80 & 6.47 & 9.14\\
4 & Chana-S & 8.34 & [7.44, 9.23] & 13.73 & 2.94 & 6.43 & 9.58\\
\midrule
5 & Uyariq & 8.97 & [8.11, 9.81] & 14.87 & 3.08 & 6.98 & 10.28\\
\midrule
6 & Team-14 & 9.74 & [8.86, 10.59] & 16.10 & 3.37 & 8.83 & 10.32\\
\midrule
7 & Innova & 10.32 & [9.43, 11.17] & 17.16 & 3.47 & 8.75 & 11.34\\
\midrule
8 & CSILAB & 11.76 & [10.78, 12.68] & 19.71 & 3.81 & 8.71 & 13.76\\
\midrule
9 & QASR & 14.42 & [13.34, 15.45] & 23.78 & 5.06 & 10.33 & 17.09\\
10 & USP & 15.26 & [14.14, 16.34] & 25.79 & 4.72 & 13.41 & 16.46\\
\midrule
11 & Team-4 & 21.94 & [20.67, 23.13] & 36.33 & 7.54 & 15.76 & 25.97\\
\midrule
12 & UCSP & 24.84 & [23.22, 26.49] & 39.96 & 9.72 & 22.14 & 26.60\\
\midrule
-- & omniASR-LLM-7B & 11.15 & [10.23, 12.12] & 18.81 & 3.50 & 12.04 & 10.57\\
-- & XLS-R-CPT-silver & 16.41 & [15.26, 17.50] & 27.42 & 5.41 & 12.44 & 19.01\\
-- & XLS-R-CPT-validated & 18.40 & [17.24, 19.51] & 30.53 & 6.26 & 13.06 & 21.88\\
\bottomrule
\end{tabular}
\end{table}

Table~\ref{tab:results} shows the results. Chana-L has the best score (7.25, WER 11.93\%, CER 2.57\%) and is statistically tied with Chana-M (7.37).
Espiral and Chana-S form the next group, followed by Uyariq. The 12 systems fall into nine groups, from 7.25 to 24.84 (WER 11.93--39.96\%), and three group boundaries have $0.01<p<0.05$.

The off-the-shelf omniASR-LLM-7B baseline sets a 11.15 score. Six systems, are significantly better than it: Chana-L by 3.9 points (95\% CI $[3.1, 4.8]$) down to Team-14's system by 1.4 ($[0.5, 2.3]$). Innova (0.8 points) is not significantly better, CSILAB is level, and four systems are significantly worse. With speaker-level resampling, which has little power with seven speakers, only Chana-L, Chana-M, Espiral and Chana-S remain significantly better (Uyariq $p=0.10$, Team-14 $p=0.18$). The six best systems improve on this baseline by 3.2 to 6.1 score points on scripted speech but by only 0.3 to 2.5 points on spontaneous speech.

\subsubsection{Analysis.}
\label{sec:t1-analysis}
\begin{figure}[t]
\centering
\includegraphics[width=\textwidth]{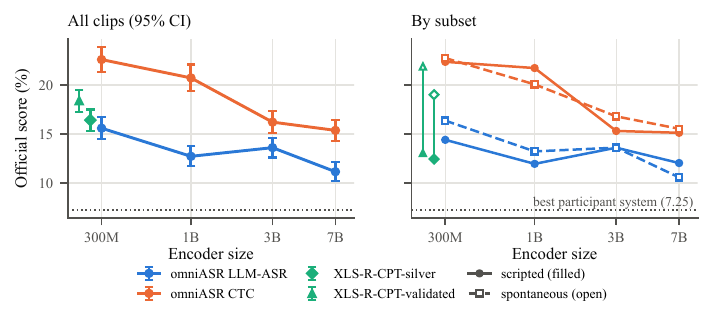}
\caption{Baselines by encoder size and architecture. Left: official score with 95\% confidence intervals. Right: scripted (filled) and spontaneous (open) subsets. The XLS-R-CPT models (300M) are offset to the left, and the dotted line marks the best participant system.}
\label{fig:omni}
\end{figure}

We now discuss the Task~1 findings.
\paragraph{(a) Broad pre-training vs.\ fine-tuning.}
\label{sec:t1-omni}
Fig.~\ref{fig:omni} compares the ten baselines (Omnilingual ASR family of models): LLM-ASR is better than CTC at every encoder size, by 2.6 to 8.0 points (all $p<0.001$), and not only because it is larger: omniASR-LLM-1B (2.3B parameters) is 2.6 points better than omniASR-CTC-7B (6.5B; paired bootstrap, $p<0.001$). The omniASR models score about as well on spontaneous as on scripted speech: the difference ranges from 1.7 points better (omniASR-CTC-1B) to 2.0 points worse (omniASR-LLM-300M). Unlike every participant system, omniASR-LLM-7B does better on spontaneous than on scripted speech (scores 10.57 vs 12.04). Part of its scripted-speech
deficit is spelling convention (see Table~\ref{tab:errors}).

The XLS-R-CPT models, fine-tuned on the task's curated prompts, have a different profile: they are 6.6 and 8.8 points worse on spontaneous than on scripted speech. The two families differ in pre-training breadth, size, decoder and prior exposure to Puno Quechua, so the contrast cannot be attributed to one of these. On scripted speech, XLS-R-CPT-silver is level with omniASR-LLM-7B (12.44 vs 12.04, $p=0.51$) with less than a twentieth of its parameters. On spontaneous speech, it is 8.4
points worse (19.01 vs 10.57, 95\% CI $[7.1, 9.7]$). The 30~h of silver spontaneous transcriptions help it on spontaneous speech (2.9 points, $p<0.001$) but not on scripted speech ($p=0.16$).

\paragraph{(b) Gains over starting models.}
\label{sec:t1-adapt}
The top six systems, that overcome the baselines, name a model as their starting point (see Table~\ref{tab:systems}): Chana-S starts from omniASR-LLM-300M, Chana-L and Espiral from omniASR-LLM-7B, Innova from XLS-R-CPT-silver, and CSILAB and QASR from XLS-R-CPT-validated. The gain bundles fine-tuning with language models, rerankers, distillation and combination. All six improve on their starting model, overall and in both subsets (all $p<0.001$, clip level), but where the gain lies depends on the starting model. Measured as the relative reduction in score, from omniASR the gain is largest on scripted speech (46--55\%) and smaller on spontaneous speech (14--41\%). From XLS-R-CPT, it is as large on spontaneous speech (22--40\%) as on scripted speech (21--33\%). 

Table~\ref{tab:errors} describes that errors on word forms seen in the Common Voice text fall by 45--73\%, and errors on unseen forms by 13--34\%. Errors on Spanish-origin words fall least of all, by at most 20\%. From omniASR-LLM-7B they hardly fall, e.g., Chana-L misrecognises 94 of the 184 Spanish-origin tokens, against 95 for its starting model. The gains concentrate on the vocabulary and spelling of the training prompts, not on the Spanish-origin words of spontaneous speech.

\paragraph{(c) Impact of unseen word forms.}
\label{sec:t1-errors}
The training text is small, so most word forms are rare: 77\% of the word types in the curated Common Voice \textit{Scripted Speech} text occur once, and half of the test tokens (1{,}951 of 3{,}881) are forms that never occur in it. Counting a reference token as wrong if it is substituted or deleted, these unseen forms, which include Spanish-origin words, are misrecognised almost three times as often as seen forms (28.2\% vs 9.7\%, pooled over systems), for every system and baseline (see Table~\ref{tab:errors}), and the gap remains when the 182 unseen Spanish-origin tokens are excluded (23.6\% vs 9.7\%).
We classify every substituted word pair by the smallest difference that explains it: an ejective apostrophe, an aspiration \emph{h} or a vowel letter (\emph{e/o} vs \emph{i/u}), see Table~\ref{tab:errors}. Such single-feature substitutions are a minority (5--15\% of substitutions, including rare \emph{ñ/n} and mixed cases), largest for the strongest systems. The vowel class is the largest: pooled over systems, 301 substitutions write \emph{i/u} where the reference keeps the Spanish \emph{e/o} (\emph{pero}$\to$\emph{piru}) and only 53 go the other way. Ejectives and aspirates are phonemic contrasts, so those two classes are recognition errors, not spelling variants. 

\begin{table}[t]
\centering
\caption{Error analysis. S/D/I: substitutions, deletions, insertions (\% of reference words). Single-feature: share of substitutions that differ from the reference only in an ejective apostrophe, an aspiration \emph{h} or a vowel letter (\%). Bound.: words in split/merge errors (\% of reference words). Word forms: error rate (\%, substituted or deleted) on reference tokens whose form is seen or unseen in the curated Common Voice \textit{Scripted Speech} text. Origin: error rate (\%) on Spanish-origin and other reference tokens. Bold: best, underlined: second best among participant systems, in columns where lower is better (ties on the printed value share the mark); leaderboard baselines at the bottom.}
\label{tab:errors}
\footnotesize
\setlength{\tabcolsep}{2.2pt}
\begin{tabular}{lrrrrrrrrrrr}
\toprule
 & & & & \multicolumn{3}{c}{Single-feature} & & \multicolumn{2}{c}{Word forms} & \multicolumn{2}{c}{Origin}\\
\cmidrule(lr){5-7}\cmidrule(lr){9-10}\cmidrule(lr){11-12}
System & S & D & I & Ejec. & Asp. & Vow. & Bound. & Seen & Unseen & Spanish & Other\\
\midrule
Chana-L & \textbf{9.6} & \underline{1.3} & \underline{1.0} & 2.4 & 1.6 & 9.1 & \underline{0.54} & \textbf{4.0} & \textbf{17.7} & \textbf{51.1} & \textbf{8.9}\\
Chana-M & \underline{9.8} & \underline{1.3} & \underline{1.0} & 1.8 & 1.3 & 8.9 & \textbf{0.49} & \underline{4.3} & \underline{17.8} & \underline{53.3} & \underline{9.0}\\
Espiral & 11.0 & \textbf{1.2} & 1.2 & 1.2 & 2.8 & 8.0 & 0.85 & 4.7 & 19.6 & 56.5 & 10.0\\
Chana-S & 11.3 & \underline{1.3} & 1.2 & 1.8 & 1.8 & 6.4 & 0.64 & 5.0 & 20.0 & 53.8 & 10.5\\
Uyariq & 12.0 & 1.5 & 1.4 & 1.3 & 1.5 & 6.2 & 0.90 & 4.7 & 22.1 & 65.2 & 10.9\\
Team-14 & 13.2 & 1.5 & 1.4 & 1.0 & 1.6 & 7.0 & 0.98 & 4.5 & 24.8 & 77.2 & 11.6\\
Innova & 14.4 & 1.8 & \underline{1.0} & 1.1 & 2.0 & 7.0 & 1.19 & 7.1 & 25.1 & 74.5 & 13.2\\
CSILAB & 16.1 & 2.5 & 1.1 & 1.6 & 0.3 & 5.6 & 1.78 & 7.5 & 29.5 & 84.2 & 15.3\\
QASR & 19.5 & 2.9 & 1.4 & 0.8 & 0.5 & 3.2 & 1.34 & 9.6 & 35.0 & 87.5 & 19.1\\
USP & 21.6 & 3.5 & \textbf{0.7} & 1.8 & 2.3 & 3.0 & 1.75 & 16.9 & 33.2 & 86.4 & 22.0\\
Team-4 & 30.4 & 4.0 & 2.0 & 1.4 & 1.4 & 1.7 & 1.39 & 22.2 & 46.4 & 90.8 & 31.6\\
UCSP & 32.0 & 4.3 & 3.6 & 1.4 & 1.4 & 1.3 & 1.03 & 25.6 & 47.0 & 85.9 & 33.9\\
\midrule
omniASR-LLM-7B & 16.2 & 1.6 & 1.0 & 2.1 & 4.3 & 5.2 & 0.88 & 11.9 & 23.6 & 51.6 & 16.1\\
XLS-R-CPT-silver & 22.5 & 3.1 & 1.8 & 1.4 & 2.2 & 4.1 & 1.11 & 16.0 & 35.1 & 83.7 & 22.7\\
XLS-R-CPT-validated & 25.8 & 3.3 & 1.5 & 1.0 & 1.8 & 2.1 & 1.16 & 17.6 & 40.4 & 92.4 & 25.9\\
\bottomrule
\end{tabular}
\end{table}

\paragraph{(d) Spanish-origin words.}
\label{sec:t1-cs}
We use a native-speaker-checked list of 139 word types in Spanish spelling: Spanish words, Spanish roots with Quechua suffixes, and 20 personal and place names. Of these Spanish-origin tokens, 51--92\% are misrecognised, against 9--34\% of other tokens, for every system and baseline (see Table~\ref{tab:errors}). Part of this class is the loanword spelling convention: a fifth of the errors on Spanish-origin words, and a third for the best systems, differ from the reference only in vowel spelling.

\begin{figure}[t]
\centering
\includegraphics[width=\textwidth]{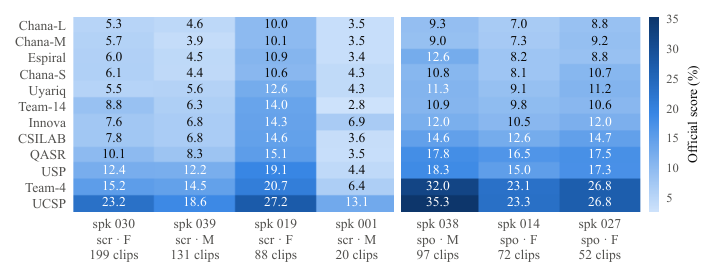}
\caption{Official score per system (rows) and test speaker (columns; left: scripted, right: spontaneous). Column labels give the speaker code, subset (scr: scripted, spo: spontaneous), gender (F/M) and number of clips.}
\label{fig:speakers}
\end{figure}

\paragraph{(e) Influence of individual speakers.}
\label{sec:t1-speakers}
Spontaneous speech is harder than scripted speech for all 12 systems, by 1.5 to 10.2 score points (Table~\ref{tab:results}), and the ranking barely changes between subsets (Spearman $\rho=0.95$). Fig.~\ref{fig:speakers} shows that scores vary across speakers within a subset as much as between subsets: speaker medians range from 3.9 to 14.2 in the scripted subset and from 10.2 to 12.3 in the spontaneous subset. With seven speakers, each in one subset only, speaker and speech-type effects cannot be separated. Within the scripted subset, spk\_019 is the hardest speaker for all 12 systems (median score across systems 14.2) and spk\_001 the easiest by median (3.9). Within the spontaneous subset, spk\_038, the only male elder, is the hardest for 10 of the 12 systems (median 12.3). 

\subsection{Task 2: Case Study on Mapuzugun}
\label{sec:task2}
Task~2 invited a first ASR system for any Indigenous language of South America without one, with no common test set. Fifteen teams registered, but only Team-3 submitted a paper, on Mapuzugun (also written Mapudungun), and the competition was postponed. Team-3 trained on the public Mapuzugun training utterances released of the IWSLT 2026 speech translation task~\cite{adelani2026speech} (78.5~h), converted to the Ragileo orthography, and fine-tuned XLS-R 300M~\cite{babu2022xlsr} with CTC, with or without continued pre-training on Mapuzugun audio, which gave a small gain (validation CER 12.4\% to 12.2\%). These results cannot be compared with any other system, and since Mapuzugun already has ASR work~\cite{duan2020resource}, the contribution is a new system rather than a first one.

\subsubsection{Analysis.}
\label{sec:t2-analysis}
We can only offer hypotheses for the low participation: (i)~Task~1 offered an easier path (13 of the 15 Task~2 registrants also registered for it), (ii)~the languages named at registration have little or no public transcribed speech, and (iii)~each team had to design its own evaluation. A future Task~2 should announce target languages and data pointers early, provide community-built test sets, and accept data papers.

\subsection{Task 3: Educational and Literacy Resources}
\label{sec:task3}
Task~3 invited educational and literacy resources built on Indigenous-language datasets. Seventeen teams registered and nine submitted a resource with a paper. One was desk-rejected: ``SoyQuechua Números: Un Modelo Generativo para el Sistema Numérico Quechua'' due to not fullfill the format requirements in terms of length and language of presentation, so we report the eight reviewed resources, see descriptions in Table~\ref{tab:task3}. The resources address five varieties (four named, one unspecified) and the best reviewed paper resulted on Wasi-y-kuna-pi as the best resource.

\begin{table}[t]
\centering
\caption{Task~3 resources (self-reported). Task data: uses the shared-task datasets. Speech: ASR (A), speech synthesis (TTS) or none. Evaluation as reported by the team. Links as given in the papers, reachable on 8 November 2026; --: no public link given.}
\label{tab:task3}
\scriptsize
\setlength{\tabcolsep}{2.5pt}
\begin{tabular}{@{}lllcclc@{}}
\toprule
Resource & Variety & Type & Task data & Speech & Evaluation & Link\\
\midrule
Wasi-y-kuna-pi & Puno & talking morphology reader & \checkmark & A & segmenter accuracy & \href{https://pchinodev.github.io/wasiykunapi/}{web}\\
Paqocha Analyzer & Puno & audio concordancer & \checkmark & A & pilot, $n=6$ & \href{https://paqocha-analyzer.vercel.app/}{web}\\
Linkuni & Puno & audio phrasebook & \checkmark & A & simulated test & --\\
Killa & Ayacucho & visual novel + LLM chat & & -- & pre/post pilot, $n=12$ & \href{https://lonelynode.itch.io/killa}{web}\\
QuechuaQuest & Cochabamba & gamified course + LLM & & A, TTS$^{a}$ & usability, $n=15$ & \href{https://github.com/RassiPerez87/quechuaquest}{code}\\
Simi & Ayacucho & vocabulary web app & & -- & automated tests & \href{https://estephanypaniagua.github.io/quechua-learning-platform/}{web}\\
Quechua WordNet & Cusco & lexical database + MT & & -- & BLEU/chrF & \href{https://simikuna.org}{web}\\
Mayu & n.s. & sky-knowledge website & & -- & development checks & --\\
\bottomrule
\end{tabular}

\smallskip
\raggedright
$^{a}$~Browser speech services with Spanish voices. n.s.: not stated.
\end{table}

The three resources that use the task data, all for Puno Quechua, turn the speech corpora into learning material with Task~1 technology. \textbf{Wasi-y-kuna-pi} segments the curated sentences with a rule-based morphological analyser and aligns each word to Common Voice recordings, so that learners can hear every word and suffix. \textbf{Paqocha Analyzer} is an audio concordancer over the validated spontaneous speech. \textbf{Linkuni} drafts phrasebook transcripts of spontaneous clips with ASR. The other five draw on dictionaries, textbooks or their own recordings. Two of them add an LLM-based chat, and the Quechua WordNet is machine-translated.

The teams' own evaluations were mostly technical: three report a small user study without a control group (6 to 15 participants), none a learning outcome measured over time, and only two report that native speakers reviewed the
content (\textbf{Killa}, \textbf{Paqocha Analyzer}). No paper reports speaker review of machine-generated or machine-translated content, which risks presenting errors or outsiders' representations of cultural knowledge as authoritative.

\section{Lessons for Future Shared Tasks and Limitations}
\label{sec:discussion}
\emph{Technical.} 
(i) Splits should be sentence- and audio-disjoint for scripted and spontaneous speech, and checked against every released partition. 
(ii) Test files should carry no exploitable metadata unless intended; three systems used the speech-type label. (iii) Scoring all submissions together allows checks no single team can make: errors shared by every system flag reference problems. (iv) Development and test sentences should lie outside the data seen by public base models, and the Common Voice version each base model was trained on should be recorded and traced.

\emph{Organisational.} (i) An open task without a test set (Task~2) drew registrations but almost no submissions. Tasks need data and an evaluation from the start. (ii) Baselines should come with transcriptions and model cards, and include a broad off-the-shelf model and an in-language fine-tuned one.

\emph{Community.} (i) Spontaneous elder speech was the hardest and, in our view, the most valuable part of the benchmark: future editions should prioritise this. (ii) More text should be included, especially spontaneous and code-switched text with loanword spellings agreed with speakers and teachers. (iii) Task~3 resources should be evaluated with learners and reviewed by speakers. (iv) Results should be returned to the speakers in Quechua and Spanish, and community partners should help organise and review.

\emph{Consent and data sovereignty.} The training data come from Common Voice, whose contributors consent to a CC0--1.0 release. The test set was recorded for the shared task. Speakers are pseudonymised, and the test set is not released with this paper due to speakers' specific terms and usage permissions.

\emph{Limitations.} The test set is small (59 minutes, seven speakers, one with 45\% of the scripted clips and two with 84\% of the spontaneous words), and gender is confounded with speaker, age and speech type, so no result by speaker group generalises. Spontaneous references come from a single transcriber, without inter-annotator agreement, and two scripted references are probably incomplete. Recordings were made in uncontrolled conditions.

\section{Conclusion}
\label{sec:conclusion}
SIMBig 2026 hosted the first shared task on Puno Quechua ASR, on a new test set of scripted and spontaneous speech, alongside an open ASR task and a resources task. Twelve systems from ten teams reached WERs from
11.9\% to 40.0\%. The best systems adapt a large multilingual model trained on the language and select among many candidates, and gains over a starting model are largest where it was weakest. The remaining errors concentrate on unseen word forms, and on Spanish-origin words, and scores vary strongly between individual speakers.

The open Task~2 drew fifteen registrations but a single submission. A future edition should announce target languages and provide community-built test sets or a common protocol.
Eight resources, for four named Quechua varieties and one unspecified, showed in Task~3 that the shared-task speech corpora can be turned into learning material: the three
Puno Quechua resources, including the best paper, Wasi-y-kuna-pi, reuse Task~1 technology to let learners hear words and suffixes in real recordings. Future resources should be evaluated with learners and reviewed by speakers, especially where content is machine-generated.

\section{Acknowledgements}
This research was supported by UK Research and Innovation (UKRI) Frontier Research Grant EP/Y031350/1 under the UK government’s funding guarantee for ERC Advanced Grants for the project entitled ``Towards Globally Equitable Language Technologies (EQUATE)''. We thank the SIMBig 2026 organisers for hosting the shared task, Mozilla Common Voice for the Puno Quechua scripted and spontaneous speech data, and Illariy Ch'aska, the community speakers in Puno region, to the Director of Social Projection and Cultural Extension of the National University of the Altiplano of Puno, Dr. Milder Zanabria Ortega, and the Puno Regional Government's Vice Governor, Dr. Eladia Margot De La Riva Valle, for their support.

%
%
%
\bibliographystyle{splncs04-999}
\bibliography{999}

@inproceedings{huaman2026puno,
    title = "Building Community-Centred {NLP} Resources for {P}uno {Q}uechua",
    author = "Huaman, Elwin  and
      Gamarra Lafuente, Adrian  and
      Cordova, Johanna  and
      Korhonen, Anna",
    editor = "Mager, Manuel  and
      Ebrahimi, Abteen  and
      Bui, Minh Duc  and
      Pugh, Robert  and
      Oncevay, Arturo  and
      Chiruzzo, Luis  and
      Solano, Rolando Coto  and
      Rijhwani, Shruti  and
      von der Wense, Katharina",
    booktitle = "Proceedings of the Sixth Workshop on {NLP} for Indigenous Languages of the {A}mericas ({A}mericas{NLP})",
    month = jul,
    year = "2026",
    address = "San Diego, California, USA",
    publisher = "Association for Computational Linguistics",
    url = "https://aclanthology.org/2026.americasnlp-6.13/",
    doi = "10.18653/v1/2026.americasnlp-6.13",
    pages = "147--152",
    ISBN = "979-8-89176-415-6"
}

@inproceedings{huaman2026quechua,
  title     = {{Quechua} Speech Datasets in {Common Voice}: The Case of {Puno Quechua}},
  author    = {Huaman, Elwin and Huaman, Wendi and Huaman, Jorge Luis and Quispe, Ninfa},
  editor    = {Lossio-Ventura, Juan Antonio and Medina Rodriguez, Rosario and Zilberman, Jack and Paz Espinoza, Freddy Alberto and Alatrista-Salas, Hugo},
  booktitle = {Information Management and Big Data},
  series    = {Communications in Computer and Information Science},
  volume    = {2895},
  publisher = {Springer Nature Switzerland},
  address   = {Cham},
  year      = {2026},
  pages     = {184--193},
  isbn      = {9783032203229},
  doi       = {10.1007/978-3-032-20322-9_13}
}

@misc{mdc_scs27,
  title        = {{Mozilla Common Voice} Scripted Speech 27.0 -- {Puno Quechua} ({qxp}) (cv-corpus-27.0-2026-09-11)},
  author       = {{Mozilla Common Voice}},
  howpublished = {Mozilla Data Collective},
  year         = {2026},
  url          = {https://mozilladatacollective.com/datasets/cmu62ctgp00o9nq07canzmu07},
  note         = {Dataset; 25,423 clips, 34.88 h (31.18 h validated), 81 speakers. Licence CC0-1.0}
}

@misc{mdc_sps5,
  title        = {{Mozilla Common Voice} Spontaneous Speech 5.0 -- {Puno Quechua} ({qxp}) (sps-corpus-5.0-2026-09-11)},
  author       = {{Mozilla Common Voice}},
  howpublished = {Mozilla Data Collective},
  year         = {2026},
  url          = {https://mozilladatacollective.com/datasets/cmu60wldk00jcnq07eaxdrdl5},
  note         = {Dataset; 7,305 clips, 35.41 h (5.18 h validated), 110 speakers. Licence CC0-1.0}
}

@article{pratap2024mms,
  title   = {Scaling Speech Technology to 1,000+ Languages},
  author  = {Pratap, Vineel and Tjandra, Andros and Shi, Bowen and Tomasello, Paden and Babu, Arun and Kundu, Sayani and Elkahky, Ali and Ni, Zhaoheng and Vyas, Apoorv and Fazel-Zarandi, Maryam and Baevski, Alexei and Adi, Yossi and Zhang, Xiaohui and Hsu, Wei-Ning and Conneau, Alexis and Auli, Michael},
  journal = {Journal of Machine Learning Research},
  year    = {2024},
  volume  = {25},
  number  = {97},
  pages   = {1--52},
  url     = {http://jmlr.org/papers/v25/23-1318.html}
}

@misc{omnilingual2025,
  title         = {Omnilingual {ASR}: Open-Source Multilingual Speech Recognition for 1600+ Languages},
  author        = {{Omnilingual ASR team} and Gil Keren and Artyom Kozhevnikov and Yen Meng and Christophe Ropers and Matthew Setzler and Skyler Wang and Ife Adebara and Michael Auli and Can Balioglu and Kevin Chan and Chierh Cheng and Joe Chuang and Caley Droof and Mark Duppenthaler and Paul-Ambroise Duquenne and Alexander Erben and Cynthia Gao and Gabriel Mejia Gonzalez and Kehan Lyu and Sagar Miglani and Vineel Pratap and Kaushik Ram Sadagopan and Safiyyah Saleem and Arina Turkatenko and Albert Ventayol-Boada and Zheng-Xin Yong and Yu-An Chung and Jean Maillard and Rashel Moritz and Alexandre Mourachko and Mary Williamson and Shireen Yates},
  year          = {2025},
  eprint        = {2511.09690},
  archivePrefix = {arXiv},
  primaryClass  = {cs.CL},
  doi           = {10.48550/arXiv.2511.09690},
  url           = {https://arxiv.org/abs/2511.09690}
}

@inproceedings{babu2022xlsr,
  title     = {{XLS-R}: Self-supervised Cross-lingual Speech Representation Learning at Scale},
  author    = {Babu, Arun and Wang, Changhan and Tjandra, Andros and Lakhotia, Kushal and Xu, Qiantong and Goyal, Naman and Singh, Kritika and von Platen, Patrick and Saraf, Yatharth and Pino, Juan and Baevski, Alexei and Conneau, Alexis and Auli, Michael},
  booktitle = {Proc. Interspeech 2022},
  publisher = {ISCA},
  year      = {2022},
  pages     = {2278--2282},
  doi       = {10.21437/Interspeech.2022-143}
}

@inproceedings{ebrahimi2022findings,
  title     = {Findings of the Second {AmericasNLP} Competition on Speech-to-Text Translation},
  author    = {Ebrahimi, Abteen and Mager, Manuel and Wiemerslage, Adam and Denisov, Pavel and Oncevay, Arturo and Liu, Danni and Koneru, Sai and Ugan, Enes Yavuz and Li, Zhaolin and Niehues, Jan and Romero, Monica and Torre, Ivan G and Alum{\"a}e, Tanel and Kong, Jiaming and Polezhaev, Sergey and Belousov, Yury and Chen, Wei-Rui and Sullivan, Peter and Adebara, Ife and Talafha, Bashar and Inciarte, Alcides Alcoba and Abdul-Mageed, Muhammad and Chiruzzo, Luis and Coto-Solano, Rolando and Cruz, Hilaria and Flores-Sol{\'o}rzano, Sof{\'i}a and L{\'o}pez, Aldo Andr{\'e}s Alvarez and Meza-Ruiz, Ivan and Ortega, John E. and Palmer, Alexis and Salazar, Rodolfo Joel Zevallos and Stenzel, Kristine and Vu, Thang and Kann, Katharina},
  booktitle = {Proceedings of the NeurIPS 2022 Competitions Track},
  editor    = {Ciccone, Marco and Stolovitzky, Gustavo and Albrecht, Jacob},
  series    = {Proceedings of Machine Learning Research},
  volume    = {220},
  pages     = {217--232},
  publisher = {PMLR},
  year      = {2022},
  url       = {https://proceedings.mlr.press/v220/ebrahimi23a.html}
}

@inproceedings{adelani2026speech,
    title = "Speech Translation and Metrics in 2026: Findings of the {IWSLT} Campaign",
    author = {Adelani, David Ifeoluwa  and
      Agostinelli, Victor  and
      Anastasopoulos, Antonios  and
      Bentivogli, Luisa  and
      Bojar, Ond{\v{r}}ej  and
      Brati{\`e}res, S{\'e}bastien  and
      Carpuat, Marine  and
      Carraro, Fabr{\'i}cio  and
      Cattoni, Roldano  and
      Cettolo, Mauro  and
      Chen, Lizhong  and
      Federico, Marcello  and
      Gaido, Marco  and
      Gupta, Mahendra  and
      Han, HyoJung  and
      Hatami, Ali  and
      Howe, Lewis C.  and
      Javorsk{\'y}, D{\'a}vid  and
      Jeon, Yejin  and
      Kasztelnik, Marek  and
      Laurent, Antoine  and
      Liu, Danni  and
      Luu, Nam  and
      Ma, Min  and
      Mach{\'a}{\v{c}}ek, Dominik  and
      Maltais, Marie  and
      Matusov, Evgeny  and
      McCrae, John  and
      Meng, Chutong  and
      Maurya, Chandresh Kumar  and
      Mohammadamini, Mohammad  and
      Moslem, Yasmin  and
      Murray, Kenton  and
      Nakamura, Satoshi  and
      Negri, Matteo  and
      Niehues, Jan  and
      Ojha, Atul Kr.  and
      Ortega, John E.  and
      Ouyang, Siqi  and
      Papi, Sara  and
      Pol{\'a}k, Peter  and
      Retkowski, Fabian  and
      S{\'a}nchez, Stephanny  and
      Savoldi, Beatrice  and
      Sikasote, Claytone  and
      Sperber, Matthias  and
      St{\"u}ker, Sebastian  and
      Sudoh, Katsuhito  and
      Tahon, Marie  and
      Turchi, Marco  and
      Waibel, Alexander  and
      Wilken, Patrick  and
      Zevallos, Rodolfo Joel  and
      Zouhar, Vilem  and
      Z{\"u}fle, Maike},
    editor = "Salesky, Elizabeth  and
      Anastasopoulos, Antonios  and
      Negri, Matteo  and
      Federico, Marcello",
    booktitle = "Proceedings of the 23rd International Conference on Spoken Language Translation ({IWSLT} 2026)",
    month = jul,
    year = "2026",
    address = "San Diego, USA (in-person and online)",
    publisher = "Association for Computational Linguistics",
    url = "https://aclanthology.org/2026.iwslt-1.39/",
    doi = "10.18653/v1/2026.iwslt-1.39",
    pages = "336--422",
    ISBN = "979-8-89176-411-8"
}

@inproceedings{peterson2021openasr20,
  title     = {{OpenASR20}: An Open Challenge for Automatic Speech Recognition of Conversational Telephone Speech in Low-Resource Languages},
  author    = {Peterson, Kay and Tong, Audrey and Yu, Yan},
  booktitle = {Proc. Interspeech 2021},
  publisher = {ISCA},
  year      = {2021},
  pages     = {4324--4328},
  doi       = {10.21437/Interspeech.2021-1930}
}

@unpublished{cordova2026creating,
  title  = {Creating Small {ASR} Models For Low-resource Languages From Similar Languages: The Cases Of {Betawi} and {Puno Quechua}},
  author = {Cordova, Johanna and Wang, Ilaine and Zaruma, Jocelyn and Chelbi, Oumaya and Malderez, Alexis and Huaman, Elwin},
  year   = {2026},
  month  = may,
  note   = {Preprint, HAL Id: hal-05624964},
  url    = {https://hal.science/hal-05624964}
}

@inproceedings{zevallos2020automatic,
  title     = {Automatic Speech Recognition of {Quechua} Language Using {HMM} Toolkit},
  author    = {Zevallos, Rodolfo and Cordova, Johanna and Camacho, Luis},
  editor    = {Lossio-Ventura, Juan Antonio and Condori-Fernandez, Nelly and Valverde-Rebaza, Jorge Carlos},
  booktitle = {Information Management and Big Data},
  series    = {Communications in Computer and Information Science},
  volume    = {1070},
  publisher = {Springer International Publishing},
  address   = {Cham},
  year      = {2020},
  pages     = {61--68},
  isbn      = {9783030461409},
  doi       = {10.1007/978-3-030-46140-9_6}
}

@inproceedings{taguchi2024killkan,
    title = "{K}illkan: The Automatic Speech Recognition Dataset for {K}ichwa with Morphosyntactic Information",
    author = "Taguchi, Chihiro  and
      Saransig, Jefferson  and
      Vel{\'a}squez, Dayana  and
      Chiang, David",
    editor = "Calzolari, Nicoletta  and
      Kan, Min-Yen  and
      Hoste, Veronique  and
      Lenci, Alessandro  and
      Sakti, Sakriani  and
      Xue, Nianwen",
    booktitle = "Proceedings of the 2024 Joint International Conference on Computational Linguistics, Language Resources and Evaluation ({LREC}-{COLING} 2024)",
    month = may,
    year = "2024",
    address = "Torino, Italia",
    publisher = "ELRA and ICCL",
    url = "https://aclanthology.org/2024.lrec-main.852/",
    pages = "9753--9763"
}

@article{romero2024automatic,
  title   = {Automatic Speech Recognition Advancements for Indigenous Languages of the {Americas}},
  author  = {Romero, Monica and G{\'o}mez-Canaval, Sandra and Torre, Ivan G.},
  journal = {Applied Sciences},
  volume  = {14},
  number  = {15},
  pages   = {6497},
  year    = {2024},
  doi     = {10.3390/app14156497}
}

@article{cruz2026artificial,
  title   = {Artificial Intelligence for Natural Language Processing of Low-Resource Indigenous Languages in the {Americas}: A Systematic Review of Methods, Applications, and Effectiveness},
  author  = {Cruz, Jose and Sarmiento, Vilma and Calsina, Helarf and Yana-Mamani, Victor and Pineda, Ferdinand and Romero, Christian and Huaquipaco, Saul and Baca, Luis and Mamani, Wilson},
  journal = {Machine Learning and Knowledge Extraction},
  volume  = {8},
  number  = {10},
  pages   = {341},
  year    = {2026},
  doi     = {10.3390/make8100341}
}

@article{kann2022americasnli,
  title   = {{AmericasNLI}: Machine translation and natural language inference systems for {Indigenous} languages of the {Americas}},
  author  = {Kann, Katharina and Ebrahimi, Abteen and Mager, Manuel and Oncevay, Arturo and Ortega, John E. and Rios, Annette and Fan, Angela and Gutierrez-Vasques, Ximena and Chiruzzo, Luis and Gim{\'e}nez-Lugo, Gustavo A. and Ramos, Ricardo and Meza Ruiz, Ivan Vladimir and Mager, Elisabeth and Chaudhary, Vishrav and Neubig, Graham and Palmer, Alexis and Coto-Solano, Rolando and Vu, Ngoc Thang},
  journal = {Frontiers in Artificial Intelligence},
  volume  = {5},
  pages   = {995667},
  year    = {2022},
  doi     = {10.3389/frai.2022.995667}
}

@inproceedings{zevallos2022huqariq,
  title     = {{Huqariq}: A Multilingual Speech Corpus of Native Languages of {P}eru for {S}peech {R}ecognition},
  author    = {Zevallos, Rodolfo and Camacho, Luis and Melgarejo, Nelsi},
  booktitle = {Proceedings of the Thirteenth Language Resources and Evaluation Conference},
  month     = jun,
  year      = {2022},
  address   = {Marseille, France},
  publisher = {European Language Resources Association},
  url       = {https://aclanthology.org/2022.lrec-1.537/},
  pages     = {5029--5034}
}

@inproceedings{duan2020resource,
  title     = {A Resource for Computational Experiments on {M}apudungun},
  author    = {Duan, Mingjun and Fasola, Carlos and Rallabandi, Sai Krishna and Vega, Rodolfo and Anastasopoulos, Antonios and Levin, Lori and Black, Alan W.},
  booktitle = {Proceedings of the Twelfth Language Resources and Evaluation Conference},
  month     = may,
  year      = {2020},
  address   = {Marseille, France},
  publisher = {European Language Resources Association},
  url       = {https://aclanthology.org/2020.lrec-1.350/},
  pages     = {2872--2877},
  isbn      = {979-10-95546-34-4}
}

@article{zuniga1987sobre,
  author  = {Z{\'u}{\~n}iga C., Madeleine},
  title   = {Sobre los alfabetos oficiales del quechua y el aimara},
  journal = {Allpanchis},
  volume  = {19},
  number  = {29/30},
  pages   = {469--481},
  year    = {1987},
  doi     = {10.36901/allpanchis.v19i29/30.984},
  url     = {https://revistas.ucsp.edu.pe/index.php/Allpanchis/article/view/984}
}

@inproceedings{shi2023findings,
  title     = {Findings of the 2023 {ML-SUPERB} Challenge: Pre-Training and Evaluation over More Languages and Beyond},
  author    = {Shi, Jiatong and Chen, William and Berrebbi, Dan and Wang, Hsiu-Hsuan and Huang, Wei-Ping and Hu, En-Pei and Chuang, Ho-Lam and Chang, Xuankai and Tang, Yuxun and Li, Shang-Wen and Mohamed, Abdelrahman and Lee, Hung-yi and Watanabe, Shinji},
  booktitle = {2023 {IEEE} Automatic Speech Recognition and Understanding Workshop ({ASRU})},
  publisher = {IEEE},
  year      = {2023},
  pages     = {1--8},
  doi       = {10.1109/ASRU57964.2023.10389628}
}

@article{michael2021classification,
  author  = {Michael, Lev},
  title   = {The Classification of {South American} Languages},
  journal = {Annual Review of Linguistics},
  volume  = {7},
  pages   = {329--349},
  year    = {2021},
  doi     = {10.1146/annurev-linguistics-011619-030419}
}

@book{inei2019hogares,
  author    = {{Instituto Nacional de Estad{\'i}stica e Inform{\'a}tica (INEI)}},
  title     = {Per{\'u}: Tipos y Ciclos de Vida de los Hogares, 2017},
  note      = {Chapter 7},
  publisher = {INEI},
  address   = {Lima},
  year      = {2019},
  url       = {https://www.inei.gob.pe/media/MenuRecursivo/publicaciones_digitales/Est/Lib1711/cap07.pdf}
}

\end{document}